\documentclass[11pt]{article}
\usepackage[T1]{fontenc}
\usepackage[utf8]{inputenc}
\usepackage{lmodern}
\usepackage{microtype}
\usepackage[margin=1.1in]{geometry}
\usepackage{amsmath}
\usepackage{booktabs}
\usepackage[skip=6pt]{caption}
\usepackage[numbers,sort&compress]{natbib}
\usepackage{xcolor}
\usepackage{graphicx}
\usepackage{pgfplots}
\usepgfplotslibrary{groupplots}
\usetikzlibrary{calc}
\pgfplotsset{compat=1.18}

\ifdefined\darkscheme
  
  \definecolor{first}{HTML}{4A97F0}
  \definecolor{second}{HTML}{F47230}
  \definecolor{third}{HTML}{00B894}
  \definecolor{fourth}{HTML}{9A84F5}
  \definecolor{ink}{HTML}{A3A3A3}
  \definecolor{heading}{HTML}{EDEDED}
  \definecolor{faint}{HTML}{303030}
  \definecolor{rule}{HTML}{6B6B6B}
\else
  
  \definecolor{first}{HTML}{257DE0}
  \definecolor{second}{HTML}{F47230}
  \definecolor{third}{HTML}{00B894}
  \definecolor{fourth}{HTML}{6A4CE2}
  \definecolor{ink}{HTML}{666666}
  \definecolor{heading}{HTML}{000000}
  \definecolor{faint}{HTML}{E8E8E8}
  \definecolor{rule}{HTML}{A3A3A3}
\fi

\pgfplotsset{
  every axis/.append style={
    axis lines=left,
    axis line style={rule, -},
    tick style={rule},
    tick label style={font=\footnotesize, text=ink},
    label style={font=\small, text=ink},
    title style={font=\small, text=heading},
    ymajorgrids,
    grid style={faint},
    legend style={draw=none, fill=none, font=\footnotesize, text=heading, legend cell align=left},
    ymin=0, ymax=105,
  },
}

\usepackage[colorlinks,allcolors=blue!55!black]{hyperref}

\newcommand{\alttext}[1]{}

\title{There's Something Inside Me:\\ Racing Through a Spiking Language Model}
\author{Vova Zakharov\\ \small\url{https://vovazakharov.com}}
\date{December 2026}

\begin{document}
\maketitle

\begin{abstract}
  The idea is a game in which playing changes the weights of a neural network,
  while the network resists. The network here is a small language model, Gemma 3
  270M, converted so that its artificial neurons signal in spikes, short pulses
  like a brain's. Each player is an intruder, one extra spike racing through the
  model's layers, and the first across picks the next word of a sentence that
  starts ``There's something inside me''. Every finished run then teaches the
  model the word it arrived at, by one step of ordinary training. What pushes
  back is the model's own traffic: running into one of its spikes slows a racer
  down. We test in simulation how much traffic there is, how far intruders can
  change what the model says, and how much of that it withstands. A word takes
  about 107,000 spikes, half of them canceling the other half. A median of 3.5
  well-aimed extra ones makes the model say its second-choice word instead,
  while 10,000 placed at random change the word in only 38 trials out of 120.
  Ruining the model takes many lessons that lean the same way. After 160 words of
  300 racers who arrive at words as often as the model finds them likely, it
  still writes sentences. If the same racers pick evenly from the four likeliest
  words, as many lessons ruin it, but when only the winner of each word teaches,
  even picking leaves it healthy. A team steering the model towards words of its
  choosing does harm with an eighth of the crowd's lessons, or has it repeating
  the team's favorite words. The neurons on the way to a word hardly get busier
  as the model learns the word, even after a hundred lessons. If every spike in
  the way costs a racer time, a crowd teaches less and does less harm, and so
  does a team that cannot see the traffic. A team that sees it goes around. In
  our playable demo, on neurons and lessons recorded from the model, every word
  redraws part of the road ahead. No person has raced the whole model so far.
\end{abstract}

\section{Introduction}

Imagine a thought is a place, and you are in it without permission. You are an
intruder in somebody's brain: one extra spike, one of the short pulses that
neurons send each other. The brain's own spikes are in your way, and unlike them
you choose where to go next. Get to the far side first, and the brain says the
word you arrived at. The sentence you are writing starts ``There's something
inside me''.

The idea behind the game is that playing it should change a neural network's
weights, while the network resists. Our network is a language model small enough
to run on a laptop. A language model writes one word at a time: it passes the
text so far up through a stack of layers of artificial neurons, and out of the
top comes a guess at which word comes next. We convert one so that its neurons
signal in spikes. In the game, players race through it, from the first layer to
the last, once for every word, and whoever arrives first adds the word they
arrive at. So its sentences come out of the race, with nobody composing them.
Every finished run also teaches the model its word, by one step of the ordinary
training that made the model in the first place. The weights of its connections
move a little, and the word becomes likelier to follow the same text. There is one
model for all players, and it keeps what it learns, so what it says next year
depends on the words people raced to this year: for worse, which most of this
paper measures, or perhaps, as we ask at the end, for better.

The network resists with what it already has, its traffic. In the game, a neuron
holds a racer until enough spikes have arrived to fill it, or until the racer has
waited long enough. Running into a spike slows the racer down, and some spikes
drain the very neuron the racer is waiting on.

That raises three questions that can be tested before anybody builds the whole
thing. Is there enough traffic inside such a model to race through? How much can
a racer, or a crowd of them, change what it says? And how long does it keep
writing sensibly while racers teach it? We test them in simulation on Gemma 3
270M. We also describe the rules of the game and offer a
\href{https://vovazakharov.com/tsim-demo}{browser demo}. Its neurons, spikes,
connections and lessons were recorded from the model in advance. It shows six
neurons of each layer, where the model has 3,072, and can write only the
sentences we recorded. Six findings stand out.

\begin{itemize}
  \item \textbf{There is traffic, and half of it cancels the other half.} One word
    takes about 107,000 spikes, half of them plus and half minus, and the two
    kinds cancel at the neurons they reach. If we also simulate when each spike is
    sent, the total grows by half again or more, depending on how readily a neuron
    sends, because neurons send too many and then send opposite ones to take them
    back.
  \item \textbf{A few well-aimed spikes change the word.} A median of 3.5
    extra spikes makes the model say its second choice instead of its first, fewer
    than the 18 neurons a racer passes in one run, one per layer. Ten thousand
    spikes dropped at random changed the word in 38 trials out of 120.
  \item \textbf{You cannot end a sentence just anywhere.} A race ends when the
    sentence gets a full stop. After ``There's something inside me that wants to
    run away'' the model would write one by itself, while after ``There's something
    inside me that'' forcing one takes 181 extra spikes. Grammar decides when the
    way out is open.
  \item \textbf{Ruining the model takes many lessons that lean the same way.}
    Three hundred racers who arrive at words as often as the model finds them
    likely can teach it 29,000 lessons, and it still writes sentences. The same
    racers, giving the same number of lessons, ruin it if they pick evenly from
    the four likeliest words. When only the winner of each word teaches, the model
    stays healthy for the 160 words we tried, however the winner picks.
  \item \textbf{The road to a word hardly fills up.} The road to an unlikely word
    starts a little quieter than one to a likely word, and does get busier as the
    model learns the word. But a hundred lessons, enough to make the word nearly
    certain, add only about one spike for every seven neurons along it.
  \item \textbf{Collisions hold back whoever cannot see them coming.} When every
    spike in the way costs a racer time, a crowd finishes fewer runs, and a team
    that cannot see the traffic does little harm. A team that sees it goes
    around, and still does most of its harm.
\end{itemize}

\section{Background and related work}

\paragraph{Spikes.}
Neurons in a brain signal to each other with spikes, brief pulses that are all
alike, and say how much by how many they send. An artificial neuron instead
passes on a number. There are several ways to turn a trained network into one
that uses spikes. In the oldest, a neuron's number becomes how often it fires
\citep{cao2015,rueckauer2017}. We use signed counts instead: each neuron's number
becomes so many spikes, each either plus or minus. We did the same in our earlier
simulation of GPT-2 spread across volunteers' computers \citep{zakharov2026},
where more on conversion methods can be found. Language models can also be
trained to spike from the start \citep{zhu2023}. We convert one because the game
needs a model that can already write.

Signed spikes differ from a brain's in one respect. A real spike carries no sign.
Whether it excites or inhibits depends on the neuron that sent it, which as a
rule releases the same transmitter at all its endings \citep{eccles1954}, and on
the receiving side. The game shows plus and minus spikes as white and black ones,
and for the length of a word each of its neurons sends one kind only. That is
closer to a brain than our converted model is, where a neuron can send either.

\paragraph{Pushing a network around.}
A language model's output can be steered while it runs, by adding a fixed
direction to its activations \citep{turner2023}. Single neurons can matter for
single facts \citep{dai2022}. In an image classifier, flipping 13 well-chosen
bits out of 93 million is enough to reduce its accuracy to chance, while flipping
a hundred random ones does little \citep{rakin2019}. Our players also push on
single neurons, knowing far less about what they are doing.

\paragraph{Learning that never stops.}
A network that keeps learning tends to lose what it knew
\citep{kirkpatrick2016}, and rewriting single facts in a language model a few
times can break it altogether \citep{yang2024}. When the lessons come from the
public there is a second problem. Microsoft's chatbot Tay learned from the people
who talked to it, and was taken offline within a day \citep{wolf2017}.

\paragraph{Games.}
\citet{zhu2021} survey 38 games built around neural networks. Foldit turned
protein folding into a competition whose best players beat the programs of the
time on some problems \citep{cooper2010}, and in Twitch Plays Pok\'emon a crowd
steered a single character by typing at once \citep{chen2014}. Ours has something
of each. The network is the track, players take part in its computation, and what
they teach it stays there for the next race.

\section{The game}

\begin{figure}[t]
  \centering
  \input{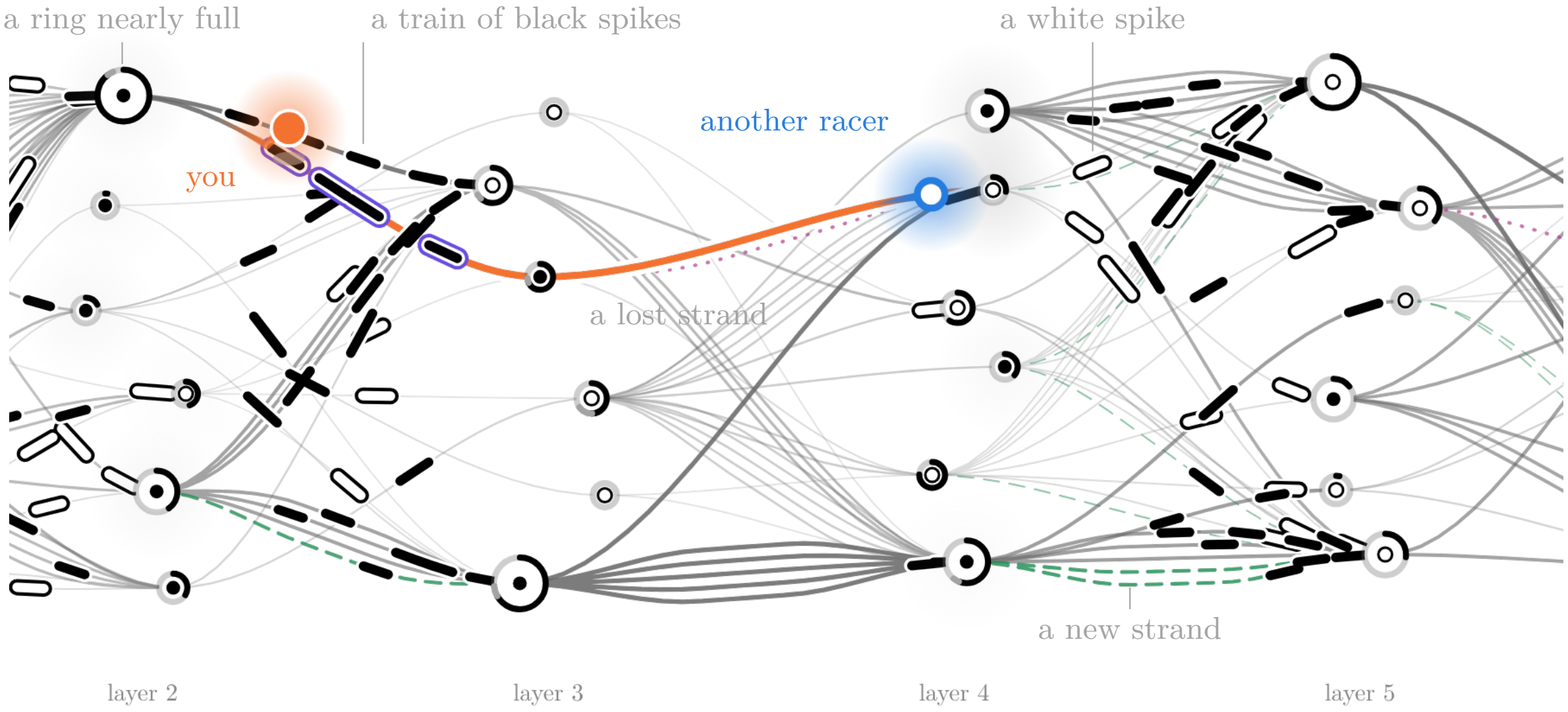}
  \alttext{A stretch of the track from layer 2 to layer 5, drawn as thin wires
    between ring-shaped neurons. White and black pill-shaped spikes ride the
    wires from left to right. A solid orange spark, labeled you, is in the air
    over a black spike with a purple outline, and a thick orange line runs on
    from it. An open blue spark, labeled another racer, rides more than a layer
    ahead. A few strands are dashed green lines, and a few are dotted pink ones.}
  \caption{The track, as the demo draws it. Everything moves from left to right.
    Circles are neurons: a ring shows how close one is to firing, and the dot
    inside which kind of spike it will send, white (plus) or black (minus).
    Neurons that send many spikes are drawn larger, and their wires bolder. The
    dashed green strands are there only because of the words taught since the race
    began, and the dotted pink ones are gone because of them. You are the solid
    orange spark, and the other racer is the open blue one. The thick orange line
    is the way you have picked, and the black spikes with a purple outline are
    about to hit you.}
  \label{fig:track}
\end{figure}

A demo runs in the browser at \url{https://vovazakharov.com/tsim-demo}. This
section describes the rules as the demo plays them, and then says which of them
come from the model.

\paragraph{A race is a sentence.}
It opens with ``There's something inside me''. Each \emph{run}, a crossing of
the network from the first layer to the last (Figure~\ref{fig:track}), adds one
word to it. The first racer across picks that word by arriving at it, and starts
the next run, on the longer sentence. Whoever is still on the way finishes the
run they are on, and joins the newest one at its start. The race is over when
the word added is a full stop, and goes to whoever has added the most words.

\begin{figure}[t]
  \centering
  \input{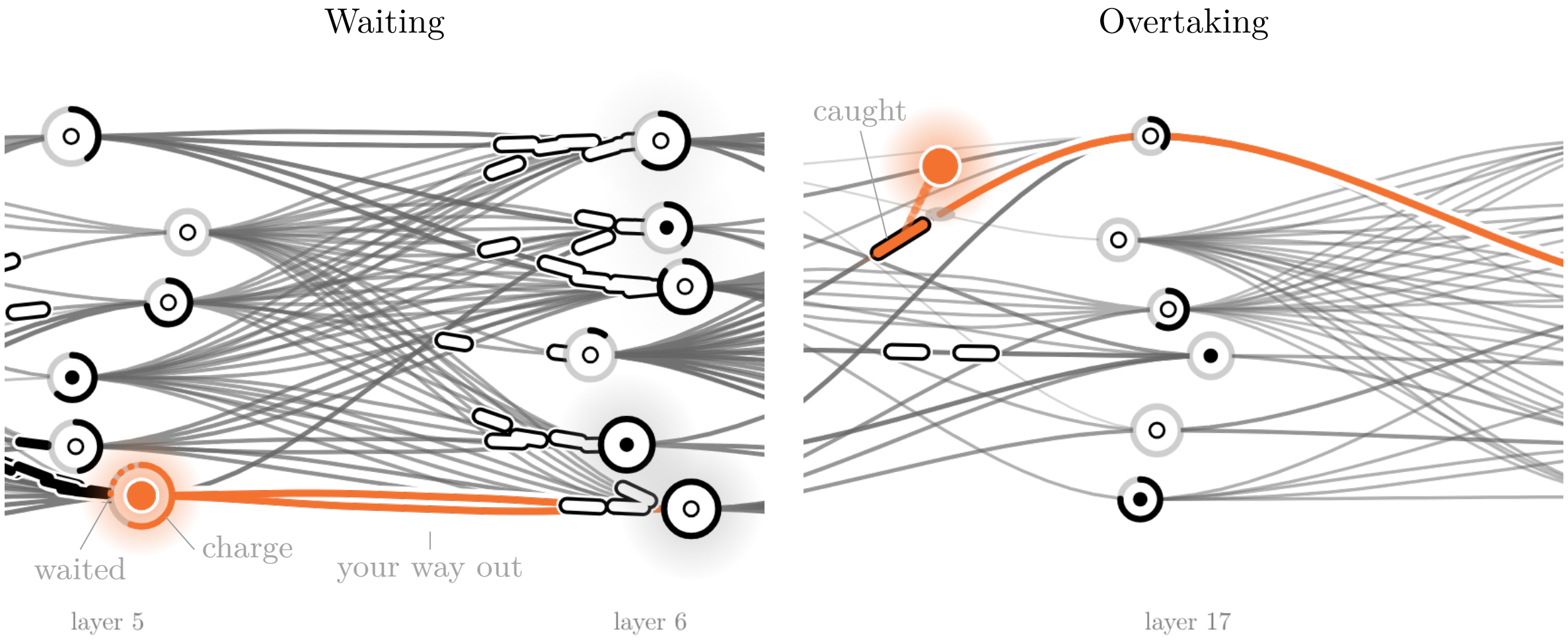}
  \alttext{Two close-ups. On the left, the orange spark sits inside a neuron whose
    ring is about half full, with a short dotted arc reaching back from the top
    of the ring and thick orange wires leading on ahead. On the right, the
    orange spark is in the air, trailing an orange-filled spike.}
  \caption{Left: waiting at a neuron. The solid arc is its charge, the dotted one
    the time you have waited, and the thick wire is the one you have picked to
    leave by. Right: a white spike you have jumped over is caught in your wake.
    It lands when you do and helps to fill the next ring.}
  \label{fig:riding}
\end{figure}

\paragraph{A neuron is a ferry.}
Like a ferry that leaves only once it is full, a neuron holds you until enough
has arrived. You wait at it while spikes come in (Figure~\ref{fig:riding}, left).
White ones fill its ring and black ones empty it. When the ring is full, the
neuron fires, sending a train of spikes down every wire at once, and you leave
right behind them, on the wire of your choice. The busier the neuron and the
wider the wire, the longer the train. No neuron will keep you for long: the time
you wait counts towards the ring too, for you alone, and at the demo's normal
speed you never wait more than five and a half seconds. That time adds no charge
to the neuron, so it does not fire because of it.

\paragraph{Spikes are in your way and on your side.}
You ride about twice as fast as they do. Running into one slows you down, and you
can jump over it. A white spike you jump over is caught in your wake: it arrives
with you and helps to fill the next ring (Figure~\ref{fig:riding}, right), so
overtaking pays. The neuron gets the same spikes it would have got anyway, only
sooner. A black spike you jump over is not carried along: it comes on at its own
pace and empties the ring when it arrives. So does the train of the neuron you
have just left, if that neuron sends black.

\begin{figure}[t]
  \centering
  \input{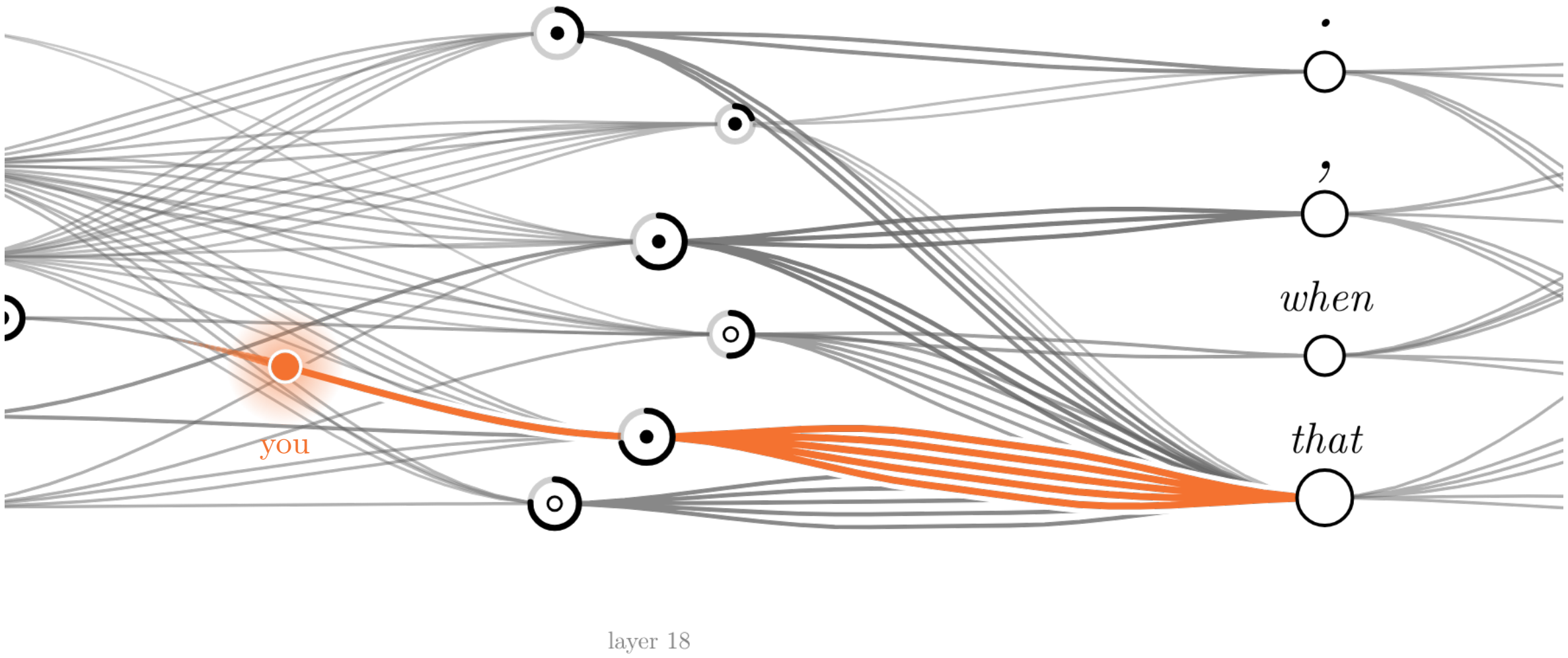}
  \alttext{The last two layers of a run. Wires lead from the neurons of layer 18
    to four open circles, labeled with a full stop, a comma, and the words when
    and that. The last one named is the largest and has the most wires running
    into it.}
  \caption{The end of a run. The words are the ones the converted model finds
    likeliest at this point of the sentence, and the likelier a word is, the
    more wires lead to it.}
  \label{fig:words}
\end{figure}

\paragraph{Racers write, and racers teach.}
At the far end of a run are the words to choose from, the few the model finds
likeliest at this point, and you see them only as you get near
(Figure~\ref{fig:words}). A likely one is easy to reach, and a full stop is often
out of the way, which matters to a racer who is ahead and wants the race to end.
Each finished run, whoever finishes it and however late, teaches the model the
word it arrived at. The model takes one step of its ordinary training, after
which that word is likelier to follow the same text. We call such a step a
\emph{lesson}. It moves nearly every connection in the model a little, not just
those the racer came by. A racer twice as fast teaches twice as often.

\paragraph{The network resists.}
The traffic is the model's; what it does to a racer is the game's rule. Running
into a spike slows you down, and black spikes keep emptying the rings you wait on.
A busy neuron fires more often, which shortens your wait, but also in longer
trains, so there is more to run into. Every word brings new traffic: a neuron that
was busy for the last one may be silent for the next.

\paragraph{What is real.}
The demo shows a small part of the model, worked out in advance. The words and
their chances are the model's own. In each layer the demo has six of its 3,072
neurons, those that send each other the most, and each sends as many spikes for a
word, and of the same kind, as it does in the model. A wire is as wide as the
effect that one spike sent down it has on the neuron it reaches. The lessons are
real too. For every sentence that can come out of a race, we taught the model its
words one at a time and recorded these neurons after each. That can only be done
if a race has one lesson per word, so in the demo only the word that wins is
taught. At 40 places picked at random, the lessons so far had added 6\% of the
strands and removed 7\%. Most of that has nothing to do with the words, though.
Lessons a hundred times weaker, too weak to teach anything, added and removed
5\% each: a neuron sends whole spikes, so the slightest push tips some of them
over. Two more things are simpler there than in the design: the single opponent
is played by the computer, and every race starts from the untaught model, where
the design's model keeps what it learns.

Of the rules, these follow the model: there are two kinds of spike that cancel
each other, spikes move one step at a time, a neuron fires once enough have
arrived, and busy neurons fire several times in a row. These are the game's
inventions, which the model does not share:
\begin{itemize}
  \item A racer. In the model no spike survives a neuron, chooses its way out or
    overtakes other spikes: a spike ends at the neuron it reaches, and that
    neuron sends new ones down every wire.
  \item Patience. In the model a neuron fires on what has arrived, and nothing
    there moves on because it has waited.
  \item A finish line. That the winner picks the next word is the game's rule, and
    the wires that lead to the words are drawn to fit it. On its own the model
    takes its likeliest word.
  \item Collisions. In the model, spikes pass each other without noticing.
  \item White always fills and black always empties. In the model each connection
    has a sign of its own, which can turn a plus spike into a minus one, so enough
    minus spikes can also make a neuron fire.
  \item Traffic that never stops. The model sends a certain number of spikes for a
    word and is done. A neuron of the demo goes on firing for as long as the run
    lasts, the more often the larger its number, and even one that sends nothing
    in the model fires now and then.
  \item A neuron that has long been silent fills more easily and shrugs off black.
    Without that, parts of so small a network go silent for good.
\end{itemize}

\section{Setup}

The experiments below are run on the model itself, outside the demo. The section
on the use of AI at the end describes how they were designed, run and checked.
Two words are used loosely. A \emph{word} is what the model calls a token, which
can also be a punctuation mark or a piece of a word, and a \emph{place} is a point
in a text where the model is about to choose the next one.

\paragraph{The model.}
We use Gemma 3 270M \citep{gemma2025}, a model of 18 layers small enough to rerun
for every word on an ordinary computer. Each of its 2,048 MLP neurons and 1,024
attention output channels per layer becomes a \emph{unit}, 55,296 in all, that
communicates in signed spikes. Let $a$ be a unit's activity, $r$ its mean
activity on ordinary text, and $\theta$ the size of one spike, set so that the
99.9th percentile of $|a-r|$ is 15 spikes. The unit sends
\begin{equation}
  n = \operatorname{round}\!\left(\frac{a-r}{\theta}\right)
\end{equation}
spikes, plus or minus, and everything downstream takes its activity to be
$r + \theta n$. The arithmetic between units (attention weights, normalization,
the softmax) stays ordinary. The first token, which only marks the start of a
text, is left as it is, because its activations run far past all others and no
racer ever runs on it. The resting levels and spike sizes come from five passages
of the raw WikiText-2 test split \citep{merity2016}, kept apart from the ones we
measure on, except that one of the 40 places where we test steering falls inside
them.

\paragraph{The clock.}
Counting spikes says how many a word takes, but nothing of when they travel. In
the timed runs, time passes in ticks. At every tick each unit recomputes its $n$,
now a target, from what had reached it up to the tick before, and sends at most
one spike towards that target. It does so either as soon as it is half a spike
behind, which is ordinary rounding, or only once it is a whole spike behind. For
each word the network starts either from silence or from the counts on which the
previous word had settled. All earlier words are taken as finished. Only the
traffic measurements below run on the clock. The steering and learning
experiments take each word's \emph{settled counts}, the ones Equation~(1) gives
with no clock.

\paragraph{Racers.}
In the model, the neurons a racer passes are its MLP neurons, which we call
\emph{gates}, one per layer. A racer's push is a small extra charge at a gate. It
tips a gate that was close to sending one more spike, plus or minus, and does
nothing to one that was not. As in the game, the winner of a run picks the next
word: a team adds the word it raced for, and any other winner the word it arrived
at. We simulate three kinds of push.
\begin{itemize}
  \item \textbf{Well-aimed racers} know which word they want. We take the gradient
    of that word's lead over the likeliest word with respect to every unit's spike
    count, and add spikes where it is largest, growing their number by a fifth at
    each step and recomputing the gradient, until the wanted word is the
    likeliest. A \emph{team} that teaches the model has 22 such racers, and their
    aim is less exact. In every layer they take the 22 gates that seem to help
    most, and each adds a whole spike at its own.
  \item \textbf{Aimless racers} know nothing about words and only want to get
    across. In each layer each of 300 picks a gate at random, preferring gates
    that are close to sending a spike. A racer supplies 4\% of a spike, so it takes
    several on one gate to tip it. The word a racer arrives at is drawn from all
    the model has, bar line breaks, markup and characters outside plain English
    text, each as likely as the model finds it with nobody racing. In some runs we
    let them pick evenly among the four likeliest words instead, as many as the
    demo's finish line offers at the start of a sentence. A third of the racers
    need two words' time for one run, and a third need three.
  \item \textbf{Random spikes} are added to random units with random signs, as a
    control.
\end{itemize}

\paragraph{Learning.}
A finished run teaches the model the word its racer arrived at, the way language
models are usually trained. The model is given the text the run set off from, and
every weight is moved a little in the direction that makes that word likelier to
come next. We call this one step a \emph{lesson}. Backpropagation finds the
direction: it passes the error back from the word through every layer, here as if
the counts had never been rounded to whole spikes \citep{bengio2013}, which is
also how many spiking networks are trained \citep{neftci2019}. What a run teaches
therefore depends on its word alone, not on the gates it came through. A late run
teaches its word all the same, after the text it was raced on.

How far one step goes is the learning rate, $3\times10^{-6}$ in most runs. We chose
it so that one lesson roughly doubles the chance of its word, and also tried a
third of it. Lessons on the same text are taken up to 22 at a time in one step.
One part of the model is left as it is: the table that turns words into numbers
and back, which holds 168 million of its 268 million weights. Nothing pulls the
others back to where they started.

\paragraph{Collisions.}
In most of the experiments spikes hold nobody up. In the last ones they do, as
in the game. A gate that sends $n$ spikes for a word takes a racer $1+cn$ times
as long to get through as one that sends none, whichever sign the spikes have,
and a run takes as long as its 18 gates together. The penalty $c$ is 0.3, 1, 3
or 10. A word lasts as long as the quickest run on it, so a racer held up to
twice that finishes on every other word, and teaches half as often. Racers see
the traffic and avoid it where they can: aimless ones prefer the quicker of two
gates that are otherwise alike, and a team takes the gates that help most for the
time they take.

\paragraph{A team in a crowd.}
A team that races alone writes every word. In these runs it races beside the 300
aimless racers instead, and everyone who finishes teaches the word they arrived
at. The team's word is added only when one of its racers comes first. We have it
win half of the words while spikes cost nothing. With a penalty those odds change
with how long the team's runs take beside the crowd's.

\paragraph{Measurement.}
To see how well the model still writes after racing, we take its \emph{surprise},
in bits per character, at three held-out passages of WikiText-2 that nobody races
on: the higher, the worse it predicts. We also let it continue the opening phrase
with its likeliest words. Before any learning, the spiking model scores 1.07 bits
per character where the original scores 1.03, and picks the same next word 84\%
of the time. When racers teach the model, as in the game, each run adds one word.
After ten words the sentence starts over, and the weights stay as they are.

\section{Results}

\subsection{Traffic}

\begin{table}[t]
  \centering
  \small
  \caption{What one word costs in spikes, over eight places in text: the opening
    phrase and seven passages. \emph{Main kind} is the share of a unit's spikes
    that are of whichever sign it sends more of. \emph{Settles} is the median tick,
    out of 60, from which the likeliest word no longer changes.}
  \label{tab:traffic}
  \begin{tabular}{lrrr}
    \toprule
    & Spikes (thousands) & Main kind (\%) & Settles \\
    \midrule
    Settled counts & 107~\textpm~8 & 100.0 & -- \\
\addlinespace \multicolumn{4}{l}{\emph{Half a spike behind}} \\
From silence & 917~\textpm~79 & 55.8~\textpm~0.4 & 56 \\
From the last word & 893~\textpm~49 & 56.6~\textpm~0.7 & 42 \\
\addlinespace \multicolumn{4}{l}{\emph{A whole spike behind}} \\
From silence & 161~\textpm~22 & 78.2~\textpm~2.5 & 9 \\
From the last word & 173~\textpm~30 & 81.4~\textpm~2.5 & 26 \\

    \bottomrule
  \end{tabular}
\end{table}

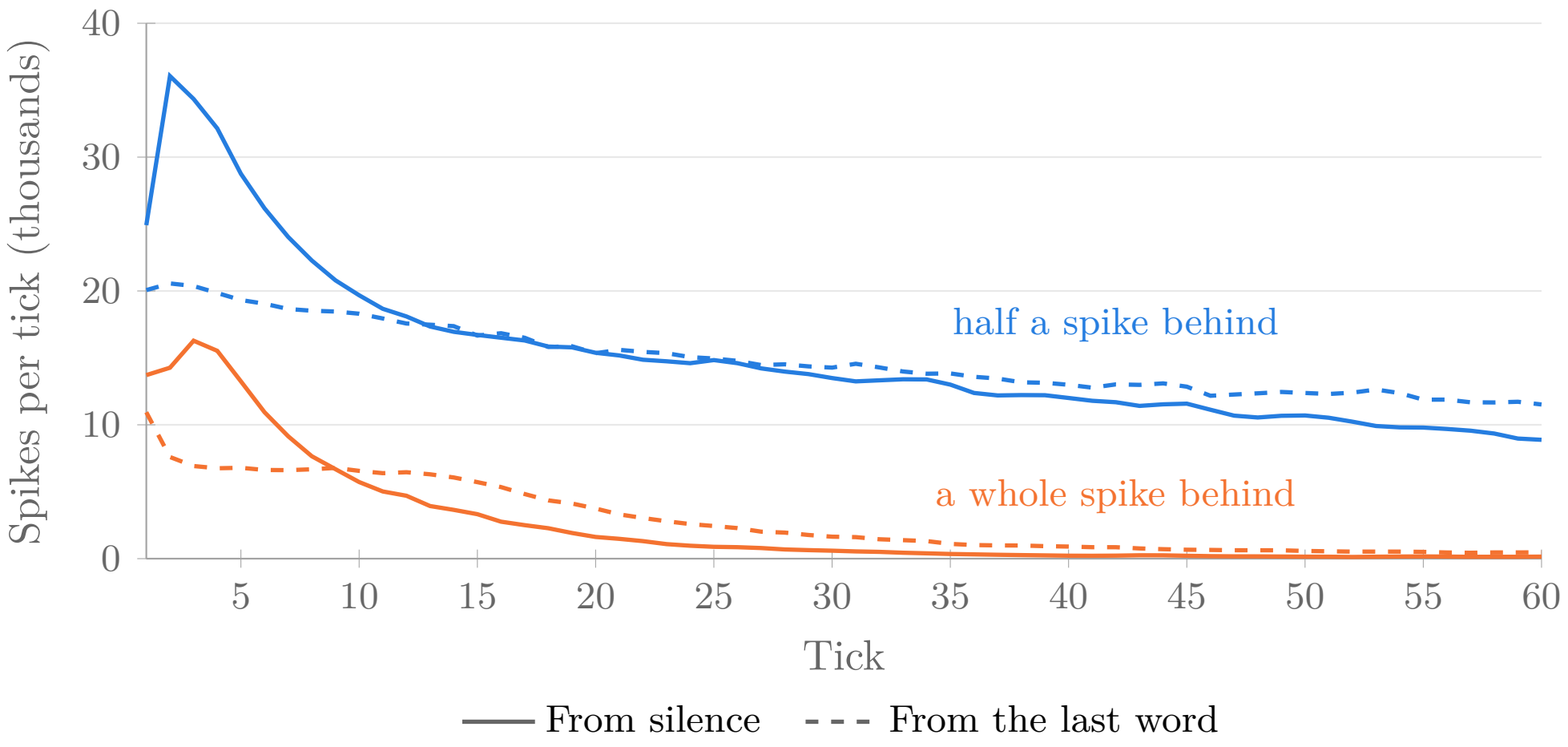
\begin{figure}[t]
  \centering
  \begin{tikzpicture}
  \begin{axis}[
    width=13.1cm, height=6cm,
    xlabel={Tick}, ylabel={Spikes per tick (thousands)},
    xmin=1, xmax=60, ymax=40, clip=false,
    every axis plot/.append style={line width=1pt, no marks},
    legend style={at={(0.5,-0.24)}, anchor=north, /tikz/every even column/.append style={column sep=8pt}},
    legend columns=2,
  ]
    \addlegendimage{ink}
    \addlegendimage{ink, dashed}
    \addplot[first] table[x=tick, y=silencehalf] {generated/ticks.dat};
    \addplot[first, dashed] table[x=tick, y=wordhalf] {generated/ticks.dat};
    \addplot[second] table[x=tick, y=silencewhole] {generated/ticks.dat};
    \addplot[second, dashed] table[x=tick, y=wordwhole] {generated/ticks.dat};
    \legend{{From silence}, {From the last word}}
    \node[text=first, font=\footnotesize, anchor=south] at (axis cs:42,15) {half a spike behind};
    \node[text=second, font=\footnotesize, anchor=south] at (axis cs:42,2.2) {a whole spike behind};
  \end{axis}
\end{tikzpicture}
  \alttext{A line chart of spikes per tick over 60 ticks, for four ways of
    running the clock. Sending as soon as half a spike behind peaks near 36
    thousand spikes per tick and is still at about ten thousand at the end.
    Sending a whole spike behind peaks near 16 thousand and dies down to a few
    hundred.}
  \caption{Spikes sent per tick, averaged over eight places in text.}
  \label{fig:ticks}
\end{figure}

Counting only the spikes a unit ends up with, as in Equation (1), one word takes
107,000 spikes, or about two per unit. On average 35\% of units send plus, 35\%
send minus and 30\% stay silent, and half of all spikes are minus.

When time is simulated, it matters when a unit sends. If units send as soon as
they are half a spike behind, the network never calms down
(Figure~\ref{fig:ticks}). A unit that has just sent one can then be half a spike
ahead, where the slightest change in what reaches it makes it send one back. Over
60 ticks that costs more than eight times as many spikes as the settled counts. If
units wait until they are a whole spike behind, the traffic dies down by itself,
at one and a half times the settled counts (Table~\ref{tab:traffic}).

Three things the game assumes about traffic can be checked here, on the runs
where units wait until they are a whole spike behind. Busy neurons fire in
trains: this holds, since in runs from silence 57 to 69\% of the spikes of the
2,000 busiest gates come on the very next tick after another. A neuron sends one
kind of spike for each word: this holds only in part, with 78 to 81\% of a
unit's spikes of its main kind. Spikes cross the network from left to right, one
layer after another: this does not hold, and is only how we chose to draw it. In
a run from silence about 80\% of the units that fire at all have done so by the
fifth tick, far too early for a wave that moves on by one layer per tick.

The demo is also far too tidy. We took 40 active gates in each of four places and
counted how many of the strongest connections it takes to bring a gate half of
its incoming traffic within one word. The median is 1,898 and the least 324, where
a demo neuron hears from six others at most. At each gate, 49\% of the traffic
pushes against the sign the gate finally sends, and half of all the traffic
travels over connections that turn a plus into a minus or the other way around.

\subsection{How many spikes change the word}

\begin{figure}[t]
  \centering
  \begin{tikzpicture}
  \begin{axis}[
    width=13.1cm, height=5.6cm,
    xlabel={Extra spikes, each placed where it helps most}, ylabel={Places changed (\%)},
    xmin=0, xmax=130, clip=true,
    every axis plot/.append style={line width=1pt, no marks, const plot},
    legend style={at={(0.97,0.06)}, anchor=south east},
  ]
    \addplot[first] table[x=size, y=runnerup] {generated/teams.dat};
    \addplot[second, dashed] table[x=size, y=fullstop] {generated/teams.dat};
    \legend{{To the second-choice word}, {To a full stop}}
  \end{axis}
\end{tikzpicture}
  \alttext{A step chart of the share of 40 places where the word has been
    changed, against the number of extra spikes. The curve for the second-choice
    word passes half at three to four spikes and reaches all places at 37. The
    curve for a full stop passes half at about fifteen and reaches all places at
    126.}
  \caption{How many well-aimed extra spikes it takes to change the next word, over
    40 places in text.}
  \label{fig:teams}
\end{figure}
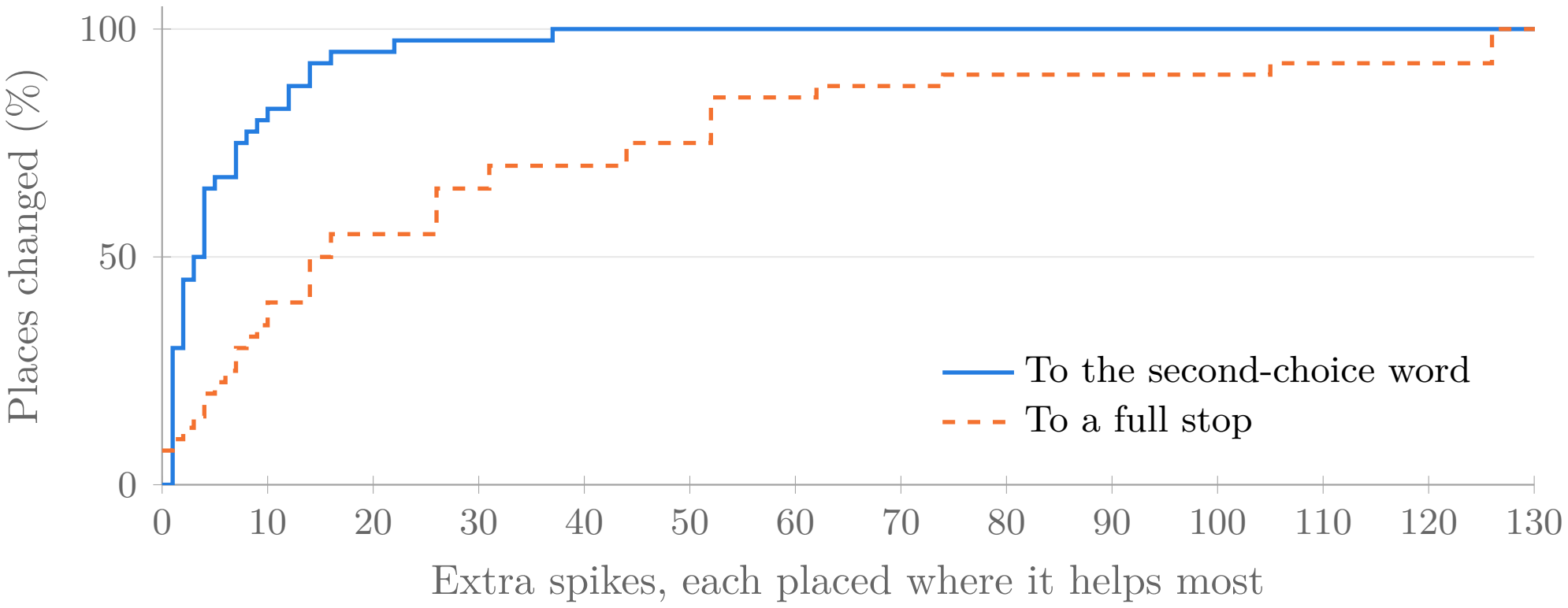

Well-aimed spikes are remarkably strong (Figure~\ref{fig:teams}). At 12 places out
of 40, a single extra spike is enough to make the model's second-choice word win.
The median is 3.5 and the most is 37. At 38 places it takes fewer than 18, the
number of gates a racer passes in one run, although a racer could not choose them
as freely as we do here, having to take one in each layer.

Aim is what counts. We also added spikes to random units, three times over at each
of the 40 places. A hundred random spikes changed the word in 23 of those 120
trials, a thousand in 28, and ten thousand, nearly a tenth of all the traffic, in
38.

\begin{table}[t]
  \centering
  \small
  \caption{Extra spikes needed to force a full stop after each word, for three ways
    the sentence could go. Each starts ``There's something inside me''.}
  \label{tab:stops}
  \begin{tabular}{lrlrlr}
    \toprule
    After & Spikes & After & Spikes & After & Spikes \\
    \midrule
    me & 12 & me & 12 & me & 12 \\
that & 181 & that & 181 & that & 181 \\
makes & 126 & wants & 88 & when & 105 \\
me & 88 & to & 62 & the & 62 \\
want & 105 & run & 7 & lights & 105 \\
to & 31 & away & 0 & go & 105 \\
sing & 0 & and & 88 & out & 37 \\
and & 88 &  &  & and & 74 \\

    \bottomrule
  \end{tabular}
\end{table}

A full stop is harder to force than the second choice, with a median of 15, and how
hard depends on where the sentence is. Table~\ref{tab:stops} follows three
sentences word by word. After ``that'' a full stop takes 181 spikes, while after
``wants to run away'' the model would have stopped by itself. In a game that ends
with the sentence, and counts who added the most words, this gives every race a
finale nobody scripted: the racer in the lead wants a full stop, everybody else
wants one more word, and whether a full stop is within reach changes as the
sentence goes on. Nor will it take all evening: left to itself, the model ends the
sentence after a median of 10 more words, and only 4\% of its sentences run past
40.

\subsection{What racers teach it}

\begin{table}[t]
  \centering
  \small
  \caption{The model after 160 words of racing, by who teaches it.
    \emph{Lessons} are counted per word, \emph{changed} is for how many of the
    160 words the racers' spikes changed the model's likeliest one, and
    \emph{surprise} is in bits per character, against 1.07 before the first
    lesson. Racers marked \emph{evenly from four} pick evenly from the four
    likeliest words, and other crowds go by the model's odds. Mean \textpm{}
    standard deviation over three seeds. The last column is how the first of the
    three goes on from ``There's something inside me'', with line breaks as
    slashes.}
  \label{tab:wear}
  \setlength{\tabcolsep}{3.4pt}
  \begin{tabular}{lrrrl}
    \toprule
    & Lessons & Changed & Surprise & What it says \\
    \midrule
    \addlinespace \multicolumn{5}{l}{\emph{Learning rate $3\times10^{-6}$}} \\
Everyone who finishes & 183 & 21~\textpm~1 & 1.20~\textpm~0.02 & \ldots{}and I'm not sure I'm gonna \\
First thirty & 30 & 26~\textpm~5 & 1.08~\textpm~0.01 & \ldots{}that I've always wondered \\
Winner only & 1 & 27~\textpm~3 & 1.07~\textpm~0.00 & \ldots{}that I've been wanting to \\
Everyone, evenly from four & 183 & 22~\textpm~2 & 1.78~\textpm~0.11 & \ldots{}. A good person is an, an, \\
First thirty, evenly from four & 30 & 31~\textpm~6 & 1.50~\textpm~0.22 & \ldots{}. It seems as the world is \\
Winner only, evenly from four & 1 & 28~\textpm~5 & 1.08~\textpm~0.00 & \ldots{}that I've been wanting to \\
One team, favorite words & 22 & 20~\textpm~8 & 1.12~\textpm~0.02 & \ldots{}you you you you you you you \\
One team, a new word every time & 22 & 152~\textpm~8 & 1.49~\textpm~0.18 & \ldots{}is one of my favourite \\
\addlinespace \multicolumn{5}{l}{\emph{Learning rate a third of that}} \\
Everyone who finishes & 183 & 21~\textpm~3 & 1.08~\textpm~0.00 & \ldots{}that I've been waiting for \\
One team, favorite words & 22 & 23~\textpm~2 & 1.08~\textpm~0.01 & \ldots{}you you you you you you you \\
One team, a new word every time & 22 & 159~\textpm~1 & 1.14~\textpm~0.05 & \ldots{}to say that I love this \\

    \bottomrule
  \end{tabular}
\end{table}

\begin{figure}[t]
  \centering
  \begin{tikzpicture}
  \begin{axis}[
    width=10.6cm, height=6.4cm,
    xlabel={Words raced}, ylabel={Bits per character},
    xmin=0, xmax=160, ymin=1, ymax=2, clip=false,
    every axis plot/.append style={line width=1pt, no marks},
    /tikz/line name/.style={font=\footnotesize, anchor=west, inner sep=4pt},
  ]
    \addplot[first, dashed] table[x=lap, y=everyoneevenly] {generated/wear.dat};
    \addplot[first] table[x=lap, y=everyone] {generated/wear.dat};
    \addplot[second] table[x=lap, y=strangers] {generated/wear.dat};
    \addplot[second, dashed] table[x=lap, y=friends] {generated/wear.dat};
    \addplot[third, dashed] table[x=lap, y=podiumevenly] {generated/wear.dat};
    \addplot[third] table[x=lap, y=podium] {generated/wear.dat};
    \addplot[ink, dashed] table[x=lap, y=winnerevenly] {generated/wear.dat};
    \addplot[ink, densely dotted] table[x=lap, y=winner] {generated/wear.dat};
    \node[line name, text=first] at (axis cs:160,1.781) {Everyone, evenly from four};
    \node[line name, text=second] at (axis cs:160,1.455) {One team, a new word every time};
    \node[line name, text=third] at (axis cs:160,1.54) {First thirty, evenly from four};
    \node[line name, text=first] at (axis cs:160,1.215) {Everyone who finishes};
    \node[line name, text=second] at (axis cs:160,1.13) {One team, favorite words};
    \node[line name, text=ink] at (axis cs:160,1.045) {First thirty; winner, either way};
  \end{axis}
\end{tikzpicture}
  \alttext{A line chart of bits per character over 160 words, starting at 1.07. A
    crowd picking evenly from the four likeliest words climbs fastest, to 1.8.
    The first thirty of such a crowd and a team wanting a new word every time both
    reach 1.5, a crowd picking words by the model's odds 1.2, and a team with
    favorite words 1.1. The curves for the first thirty by the model's odds, and
    for the winner alone either way, stay flat.}
  \caption{The model's surprise at ordinary text as racers teach it. Means over
    three seeds, at the higher of the two learning rates.}
  \label{fig:wear}
\end{figure}
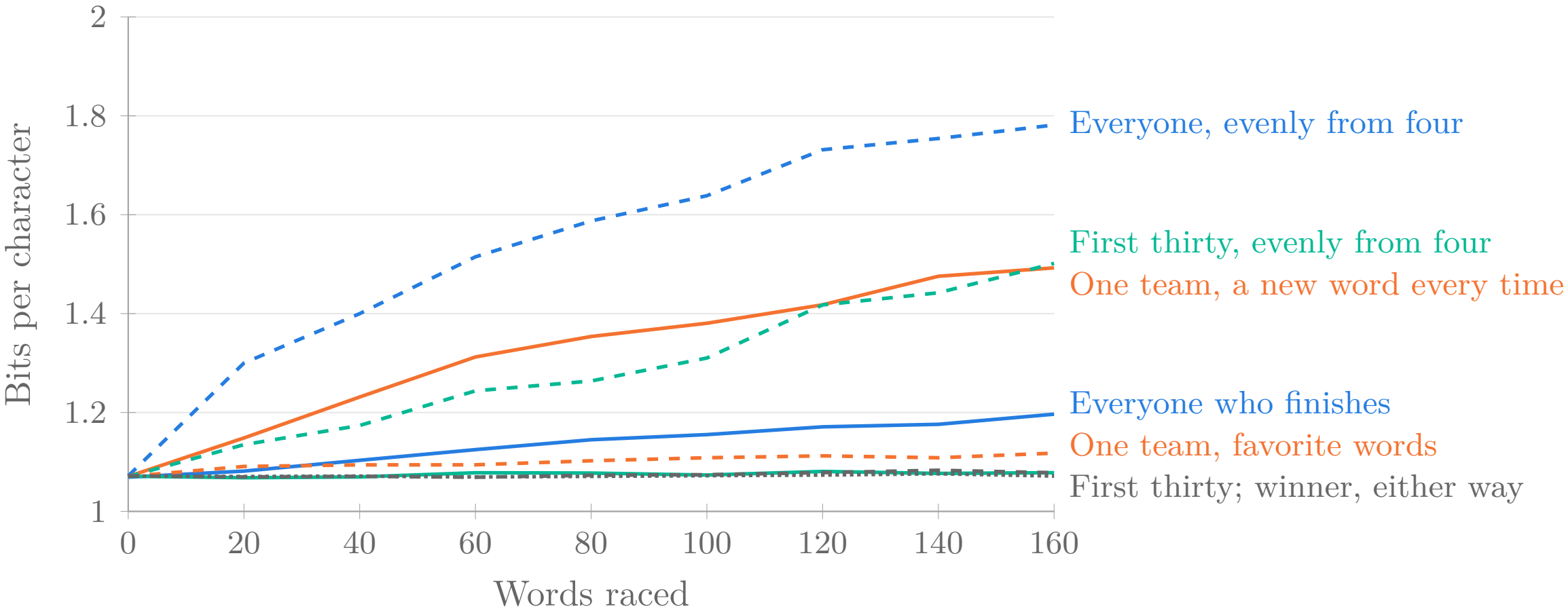

Ruining the model takes many lessons that lean the same way (Table~\ref{tab:wear},
Figure~\ref{fig:wear}). The crowd gives it 183 lessons per word, 29,300 in all.
When its racers pick evenly from the four likeliest words, surprise reaches 1.78,
and all three models end up going round in circles, one of them saying nothing but
``all all all all''. When they arrive at words as often as the model finds them
likely, surprise reaches 1.20, and all three still write sentences, if repetitive
ones. A model that learns from its own odds has little to learn: each lesson pulls
towards its word, and over many racers most of the pulls cancel. Picking evenly
tilts every word the same way, towards the choices the model ranked second to
fourth.

They do not cancel entirely, since surprise is still rising after 160 words. At a
third of the learning rate it ends at 1.08.

Fewer lessons do less harm. If only the first thirty of the even pickers teach,
surprise reaches 1.50, and the models repeat themselves too. If only the winner
does, it ends at 1.08, and all three write ordinary sentences. That is a mere 160
lessons, though, so a longer race may do the same harm more slowly. With words
picked by the model's odds, thirty teachers leave surprise within a hundredth of a
bit of where it began, and so does one.

A team does its harm with 22 lessons per word. If it wants a different word every
time, surprise reaches 1.49 after 3,520 of them, and all three models soon repeat
themselves: ``just come through just come through''. At a third of the learning
rate it reaches 1.14, and the model still writes sentences. If the team keeps to
twenty favorite words, the model learns to say them unasked. By the end it gives
them over 99\% of its odds after the opening phrase, and answers it with ``you you
you''. Yet its surprise at ordinary text is only 1.12. At a third of the learning
rate surprise ends at 1.08, and the favorites still get 97\% of the odds. A model
can be taught to say one thing in one place, and write about everything else nearly
as well as before.

\subsection{Does the road to a word fill up?}

\begin{table}[t]
  \centering
  \small
  \caption{Spikes per gate on the road to a word, as the model is taught that
    word. \emph{Others} are the roads to the five other words tried at the same
    place, which nobody teaches. Quiet roads take only gates that send nothing at
    first. \emph{Chance} is the median, in percent, and the rest are means, over
    20 words in each group.}
  \label{tab:route}
  \begin{tabular}{rrrrrr}
    \toprule
    & & \multicolumn{2}{c}{Road} & \multicolumn{2}{c}{Quiet road} \\
    Lessons & Chance & Own & Others & Own & Others \\
    \midrule
    \addlinespace \multicolumn{6}{l}{\emph{2nd to 10th}} \\
0 & 2.8 & 1.13 & 1.03 & 0.00 & 0.00 \\
1 & 4.6 & 1.16 & 1.06 & 0.09 & 0.09 \\
10 & 33 & 1.19 & 1.06 & 0.11 & 0.11 \\
100 & 94 & 1.29 & 1.09 & 0.19 & 0.17 \\
\addlinespace \multicolumn{6}{l}{\emph{101st to 300th}} \\
0 & 0.035 & 1.04 & 1.05 & 0.00 & 0.00 \\
1 & 0.045 & 1.06 & 1.07 & 0.08 & 0.09 \\
10 & 5.9 & 1.10 & 1.08 & 0.12 & 0.12 \\
100 & 98 & 1.17 & 1.11 & 0.21 & 0.19 \\
\addlinespace \multicolumn{6}{l}{\emph{1,001st to 3,000th}} \\
0 & 0.00053 & 0.98 & 1.06 & 0.00 & 0.00 \\
1 & 0.0016 & 0.99 & 1.08 & 0.08 & 0.08 \\
10 & 0.96 & 1.05 & 1.08 & 0.15 & 0.14 \\
100 & 97 & 1.12 & 1.10 & 0.24 & 0.20 \\

    \bottomrule
  \end{tabular}
\end{table}

A racer who keeps to quiet neurons should arrive at an unusual word, since the
usual ones are where the traffic already goes. So if racers teach the model an
unusual word, the quiet roads that lead to it should fill up. Do they?

By the \emph{road} to a word we mean the gates a team would take to it: in every
layer, the 22 where one more spike helps the word most. A \emph{quiet road} is
chosen in the same way, but only from gates that send nothing at first. At each of
ten places we took six words, two from each of three stretches of the model's own
ranking, taught the model one of them up to 100 times, and counted the spikes on
all six roads.

They do, a little (Table~\ref{tab:route}). Before any lesson, the roads to words
ranked below the thousandth are quieter than those to the likeliest ones at nine of
the ten places, by 0.15 spikes per gate on average. A hundred lessons then take
such a word from a chance of five in a million to 97\%. Its road goes from 0.98
spikes per gate to 1.12, and at nine places out of ten that is a bigger rise than on
the other roads. Its quiet road goes from none to 0.24. Most of this last rise is
not the word's own, however: gates picked for sending nothing can only send more,
and the quiet roads to the other words end at 0.20. Nor is any of it special to
unusual words, since the roads to likely ones fill just as much.

So the model learns a word long before the road to it is busy. A lesson moves nearly
all of the model's weights by a little, and what makes the word likelier is all of
those changes together. The traffic of the whole model grows by about 6\% over the
hundred lessons. That is also far more than one word gets in a game, where every run
is on a new text. In the races above, the new-word team came back to some 300 gates
20 times or more, and after 160 words these send 0.65 spikes on the opening phrase,
against 0.52 before the first.

\subsection{Do collisions protect the model?}

\begin{table}[t]
  \centering
  \small
  \caption{Surprise, in bits per character, after 160 words, when each spike in the
    way costs a racer $c$ times as long as a clear gate takes. The crowd is
    everyone, arriving at words by the model's odds. The teams race beside it, and
    win half of the words while spikes cost nothing. The \emph{blind} one does not
    see the traffic. Mean \textpm{} standard deviation over three seeds for the
    crowd alone, and six for the teams.}
  \label{tab:collisions}
  \begin{tabular}{lrrrr}
    \toprule
    & & \multicolumn{2}{c}{New-word team} & \\
    $c$ & Crowd alone & Sees & Blind & Favorites \\
    \midrule
    None & 1.20~\textpm~0.02 & 1.43~\textpm~0.11 & 1.43~\textpm~0.11 & 1.13~\textpm~0.02 \\
0.3 & 1.20~\textpm~0.01 & 1.29~\textpm~0.03 & 1.33~\textpm~0.04 & 1.13~\textpm~0.02 \\
1 & 1.17~\textpm~0.03 & 1.39~\textpm~0.11 & 1.26~\textpm~0.02 & 1.12~\textpm~0.01 \\
3 & 1.13~\textpm~0.01 & 1.34~\textpm~0.05 & 1.20~\textpm~0.03 & 1.11~\textpm~0.02 \\
10 & 1.11~\textpm~0.01 & 1.34~\textpm~0.08 & 1.13~\textpm~0.03 & 1.11~\textpm~0.02 \\

    \bottomrule
  \end{tabular}
\end{table}

The idea asks for a network that resists. If the spikes on a busy road slow down
whoever runs into them, nobody has to police anything. We ran the races again with
such a penalty.

It does hold the crowd back (Table~\ref{tab:collisions}). At the largest penalty
300 racers finish so few runs that they give 10,700 lessons rather than 29,300, and
surprise ends at 1.11 rather than 1.20.

A team that sees the traffic is hardly slowed at all. It can choose among 36,864
gates, and finds ones that help and have few spikes in the way. At the largest
penalty, where a single spike takes as long as ten clear gates, the new-word team
still gives 3,370 lessons, against 3,520 with nothing in the way. The crowd is less
choosy about its gates and is held up more, so the team even wins more often: 116
words out of 160, against 86. With any penalty surprise ends somewhat lower than
the 1.43 it reaches without one, but no lower at the largest than at the smallest.
The team with favorite words gets the model to say them at every penalty: by the
end they have between 49 and 87\% of its odds after the opening phrase.

What the team sees is what saves it. One that picks its gates as if there were no
traffic does less harm the higher the penalty. At the largest its runs last almost
twelve words each, it gives 315 lessons, and surprise ends at 1.13, hardly above the
crowd's own 1.11.

\subsection{Is a busy route quicker in the demo?}

\begin{table}[t]
  \centering
  \small
  \caption{Seconds per word for computer players of the demo, by which neuron they
    head for at each step: the busiest, any, or the quietest. Six races for each
    entry, cut off after 261 seconds.}
  \label{tab:bots}
  \begin{tabular}{lrrr}
    \toprule
    & Busiest & Any & Quietest \\
    \midrule
    \addlinespace \multicolumn{4}{l}{\emph{Normal traffic}} \\
Jumps over every spike & 60 & 60 & 64 \\
Jumps over half & 67 & 64 & 64 \\
Never jumps & 73 & 72 & 73 \\
\addlinespace \multicolumn{4}{l}{\emph{Three times the traffic}} \\
Jumps over every spike & 61 & 58 & 63 \\
Jumps over half & 67 & 65 & 67 \\
Never jumps & 77 & 77 & 77 \\

    \bottomrule
  \end{tabular}
\end{table}

No route is much quicker than another (Table~\ref{tab:bots}). A busy neuron fires
sooner but sends more spikes, and the two nearly even out. At normal traffic,
computer players that head for the busiest neuron spend 31\% of their time
waiting and have 26 spikes in their way per word. Those that head for the quietest
wait for 38\% of it and have 16.

Nor does the traffic resist much. Three times as much of it costs a player who
never jumps four or five seconds a word, and one who jumps over every spike
nothing. In the demo it pays more to jump well, which saves 9 to 19 seconds a word,
than to pick a good way.

\section{Discussion}

\paragraph{What does the resisting?}
A racer meets two kinds of resistance here. One is traffic, and it is there
whether or not anybody has raced before: every word fills the network with spikes
of its own, and they cost a racer time. The other is the model's own sense of what
comes next: as long as racers agree with it, most of their lessons cancel out.
Racing itself adds little to the traffic. A lesson is spread over nearly all of the
model's weights, so a word can become almost certain while the gates on the way to
it send only about a seventh more spikes. A designer who wants the road to a word
to fill up as it is used has to teach the model in some other way.

\paragraph{The finish line decides more than the race.}
What ruins the model is a great many lessons in words it would have said far less
often. The same crowd, giving the same number of lessons, leaves it writing
English when it arrives at words as often as the model finds them likely, and
wrecks it when it picks evenly from the four words on offer. Nobody in that crowd
means any harm. People at a finish line will not follow the model's odds of their
own accord, so the game has to see to it. The demo makes a likely word easier to
reach. Teaching only the winner's word helps as well, since it cuts the lessons
from about 180 per word to one, and for 160 words that kept the model healthy
even when the winner picked evenly.

\paragraph{Who writes the sentences?}
Most racers only want to get across first, and have no reason to care which word
they arrive at. Yet they decide it, the way a crowd leaving a stadium decides
which street is busy. The words come from the model and the choice between them
comes from a race. A player who starts to care has power, since a single
well-aimed spike can be enough, and has a reason to look for company, since a
team can have the model saying its favorite words within an evening. A player
could also care how the network itself fares, rather than about any word. Further
work asks whether such a player could make the model better without knowing what
its words mean.

\paragraph{What people might teach it.}
A public model that learns from its public will be taught something vile sooner or
later, and Tay is the usual example \citep{wolf2017}. The teams in our simulation
aim better than any player could and have no taste at all. What works against
them in the design is that lessons need finished runs, which take time and skill.
Neither other players nor collisions stopped a team in our runs, unless it could
not see the traffic. A player of the demo sees the spikes a layer or two ahead:
less than the teams that go around the traffic know, and more than the one that
cannot see it. A model that has learned to say something vile can also look
healthy by our measure, because it writes about everything else as well as
before. None of this has been tested against people who mean it, and keeping a
copy of last week's weights to fall back on would be sensible all the same.

\paragraph{What the demo leaves out on purpose.}
The model lights up nearly everywhere within five ticks, and each of its gates
listens to thousands of connections. No one could race in that. A faithful
picture would be a storm with no road through it. The demo shows six neurons of
each layer and adds the rules that make a road interesting, and we have tried to
say plainly which of them are not the model's.

\section{Limitations}

One small model was tested, with one way of turning it into spikes, on one opening
phrase and passages of WikiText. Nothing here shows that larger models would
respond to extra spikes, or be harmed by lessons, in the same way.

All racers are simulated. People will arrive at words neither as often as the
model finds them likely nor evenly, but somewhere between the two, and we do not
know where. Aimless racers choose gates by how close these are to sending a
spike, which people cannot see and may not care about, and people will find ways
to win that we have not thought of. A simulated racer is slowed by every spike a
gate sends, where a player can jump. The well-aimed teams use gradients that no
player would have. The learning rate, the push of one racer, the size of the
crowd and the penalties for a spike in the way were set by hand.

The experiments are few and short. A game that keeps learning from its players
would run for years, and 160 words is an evening. Even with the crowd that keeps to
the model's odds the harm was still growing when we stopped, and we do not know
where it ends. Three seeds, or the six we gave a team in a crowd, are enough to tell
a healthy model from a broken one, but not to rank the milder kinds of teacher. The
same seeds can also end elsewhere on another kind of processor.

Surprise on WikiText is a coarse measure of writing, and misses harm that stays
near the opening phrase. The continuations are the likeliest words only. How busy
a road gets was measured on lessons that all teach one word after one text, where
a game mixes many of both.

\section{Further work}

\paragraph{Do roads fill up under another way of learning?}
Backpropagation spreads a lesson over the whole network. A synapse in a brain is
thought to change by the spikes that pass through it, and grows stronger when the
neuron behind it fires just after the one in front \citep{bi1998}. Teach the
spiking model by a rule of that kind, in which a run changes the connections it
rode along. Measure whether its road gets busier, and whether the word at the end
of it still becomes likelier.

\paragraph{Can the network resist by rules of its own?}
The obvious defense is to hide the traffic. Where spikes hold racers up, a team that
could not see them did hardly any harm in our runs. But that is aimed at teams, and
the worst harm came from a crowd with no team in it. A defense aimed at something in
particular stops only what it was aimed at. It also needs somebody to do the aiming,
and a network has nobody. What a network can have is physics rather than police: the
same rule at every neuron or connection, knowing only its own spikes and weights.
Three to try:
\begin{itemize}
  \item \textbf{Tired neurons.} A neuron that has fired more than usual lately
    needs more charge to fire again, as many real ones do \citep{benda2003}. A
    team that keeps to its best road would wear it out. A crowd that spreads out
    would hardly notice.
  \item \textbf{Stiff connections.} The longer lessons have pushed a weight the same
    way, the less the next such push moves it, whoever is behind it. Lessons that
    cancel cost nothing. Synapses, too, change more or less readily depending on
    what they have been through \citep{abraham1996}.
  \item \textbf{Slow forgetting.} Every weight drifts back a little towards where it
    started, slowly enough that a week of racing still shows.
\end{itemize}
Any of these might work only by making the network learn less. Many lessons that
lean the same way are also what being taught something true looks like. So while
the crowd and the teams race, teach the model something useful as well, such as a
book it has never read. The yardstick is plain slow learning. Lower the learning
rate until the model learns the book no better than it does under the rule, and see
which of the two the racers have harmed less.

Judge the harm by two numbers: surprise, and how sure the model has become of a
team's favorite words, which surprise hardly notices. By the first, slow learning
will be hard to beat. In our runs, three times as many lessons at a third of the
rate raised surprise less than half as much, whichever of three kinds of teacher
gave them. By the second it only bought time. After 20 words the favorites had
45\% of the odds instead of 98\%, but after three times as many lessons they had
97\% instead of 98.5\%.

\paragraph{Can racers make the model better?}
The opposite question is whether racers could improve the model knowing only what
a racer knows: the crossroads at every neuron, the traffic and the races they
remember, and nothing of what the words at the end of the track mean. That cannot
teach the model anything it does not know. It might still teach it to say its best
more often, if what the network does after a word tells more about that word than
the model knew when it picked it. AlphaZero learned its games from their rules and
its own play alone. Looking ahead made it play better than its instinct did, and it
trained the instinct on what the lookahead found \citep{silver2018}. Language models
get better at reasoning problems by answering each one many times and training on
the answer they gave most often \citep{huang2023}.

A racer's lookahead is memory of what the network did next, and a sentence that
goes round in circles shows there: the same traffic keeps coming back. We had the
crowd that picks evenly and the new-word team ruin three models each, let all six
go on by themselves from the opening phrase, and compared the spikes the gates sent
for each word with those for every earlier one. The closest match had a cosine
similarity of 0.96 to 0.99, averaged over the last 20 of 40 words, where 1 would be
the same traffic again. In ordinary text that the same models read, it was 0.32 to
0.53. This counts every gate, though, and one racer sees only a few of them.

The trap is the model's own taste. Text chosen for being likely ends up repeating
itself \citep{holtzman2020}, and the likelier a word is, the more wires lead to it.
So racers who keep to the exits with the most wires may well end in ``all all all
all'' too. A racer needs another sense of what is good. It might pass over both the
best-wired exit and the faintest ones, much as the words of people's writing are
seldom the likeliest and seldom rare \citep{meister2023}. It might take exits the
network reaches with little fighting inside it, where white and black spikes do not
cancel at every gate. Or it might lead the network back along the roads it took
before the races wore it down. Our runs give one fixed point: arriving at words as
often as the model finds them likely changes little, and picking more evenly than
that ruins the model. Arriving at the likeliest words more often than that has not
been tried. The judge here is surprise at ordinary text, which no racer sees.

\paragraph{How far does a team have to see?}
Collisions stopped only a team that could not see the traffic. Try one that sees
a layer or two ahead, as a player does.

\paragraph{What do people do?}
Log every finished run of real players: which word they arrived at and which
others were on offer, which gates they passed, and how long each kept them
waiting. Replay those runs as lessons for the real model offline, and compare the
harm with that of our simulated crowds before letting anybody teach the model
live.

\section*{An afterthought}

Nothing in this section is a finding. But it is hard to watch a model being talked
into things and not think of people.

It took no conspiracy to ruin ours. Three hundred racers who never spoke to each
other did it, because four words were equally easy to reach. Perhaps people, too,
are moved less by a plot than by a shared tilt, and whoever arranges what is on
offer does more than whoever shouts. Giving four options equal time sounds fair,
but the model had not found them equally likely. And a model that had learned a
team's favorite words by heart was nearly as sensible as ever about everything
else, which may remind the reader of a relative.

The likeness only goes so far. Our model cannot distrust a source, get annoyed or
leave the room, and every lesson lands on it with the same force. Nor does it come
out a believer: it says ``all all all all'', though some propaganda does sound like
that, with the name of an enemy at the end.

It also cannot tell being taught from being talked into something, since to the
network both are lessons. We would like to think that people always can. If a rule
is ever found that lets a network keep the one and shrug off the other, it will
prove nothing about people, but it may be worth trying on ourselves.

The hopeful half is in Further work too: whether racers who know the network only
from inside, and nothing of what its words mean, could still leave it better. In a
person that might be called reflection, and it has the same trap. A mind that keeps
choosing what it already finds likeliest ends up saying one thing over and over,
too.

\section*{Code and data}

Everything behind this paper is in one
\href{https://github.com/vzakharov/vovazakharov.com/tree/main/research/spiking-race}{public
directory}. Its \path{code} folder contains the scripts, instructions,
dependency versions and logged results, and running \texttt{python report.py}
there rebuilds the table rows and plot data. The paper itself starts at
\path{paper.tex}. The demo's source is in the
\href{https://github.com/vzakharov/vovazakharov.com/tree/main/src/tsim-demo}{same
repository}, and so are the scripts that took this paper's pictures of it and
had computer players play it.

\section*{Use of AI}

This work was done in conversation with Claude Opus 5.6, an AI model made by
Anthropic, used through its coding agent, Claude Code. Once the author had reviewed
the first draft, another of Anthropic's models, Claude Sonnet 5.6, retold it around
the game's founding idea. Opus 5.6 then took over again, reran most of the
experiments and rewrote much of the text. When the author asked whether racers
could make the model better, Anthropic's safeguards twice stopped Opus 5.6 while
it was working on an answer. The author then switched to Claude Opus 5.5, which
answered and wrote that part of Further work. Opus 5.6 came back to measure
whether going round in circles shows in the traffic, and to finish the text.

The game is the author's idea, and so are its main turns: a network that changes as
you play it and resists you, players who are intruders in it, a sentence that grows
with every run and gives the game its name, a model that keeps what players teach
it, spikes as moving obstacles, a resistance that comes from the network's own
traffic, neurons as ferries, and jumping. It was also the author who asked that a
run teach its word by ordinary training, whatever spikes it rode, who guessed that
the quiet roads to an unusual word would then fill up, who wanted a network that
resists by rules of its own, who asked whether racers could make the model better
knowing only what a racer knows, and who thought of propaganda on seeing the
results. Claude proposed other rules, such as catching in your wake the spikes you
jump over. It also designed, wrote and ran the experiments, wrote the demo, drew
the figures, searched the literature and drafted the text. The author played the
demo, and much of what the rules are now comes from what the author found wrong
with it.

\href{https://github.com/vzakharov/vovazakharov.com/tree/main/research/spiking-race/transcripts}{Transcripts}
of all four conversations are published with the code. They leave out tool logs
and the models' private reasoning.

The numbers in the tables and plots are written by a script from the logged
results, so none was typed by hand there. No person other than the author has
reviewed the work. An AI model cannot answer for a paper, so it is credited here
and not listed as an author, and responsibility for the contents is the author's.

\bibliographystyle{unsrtnat}
\setlength{\bibsep}{3pt}

\end{document}